\documentclass[10.5pt,letterpaper]{article}

\usepackage[margin=1.0in, top=0.95in, bottom=1.0in]{geometry}
\usepackage{mathpazo}
\usepackage[scaled=0.92]{helvet}
\usepackage[T1]{fontenc}
\usepackage[utf8]{inputenc}
\usepackage{microtype}
\usepackage{graphicx}
\usepackage{booktabs}
\usepackage{multirow}
\usepackage{array}
\usepackage{enumitem}
\usepackage{amsmath,amssymb,amsthm,mathtools}
\usepackage{xcolor}
\usepackage{tikz}
\usetikzlibrary{arrows.meta,positioning,calc}
\usepackage{pgfplots}
\pgfplotsset{compat=1.18}
\usepackage[round,authoryear]{natbib}
\usepackage{titlesec}
\usepackage{fancyhdr}
\usepackage{caption}
\usepackage{hyperref}

\definecolor{celrust}{RGB}{187,74,55}
\definecolor{celochre}{RGB}{216,162,70}
\definecolor{celblue}{RGB}{52,88,120}
\definecolor{celink}{RGB}{34,35,33}
\definecolor{celmuted}{RGB}{110,106,99}
\definecolor{celpaper}{RGB}{250,247,240}
\definecolor{celline}{RGB}{214,208,199}

\definecolor{cblue}{RGB}{28,93,153}
\definecolor{cteal}{RGB}{0,138,115}
\definecolor{corange}{RGB}{217,95,2}
\definecolor{cpurple}{RGB}{117,75,163}
\definecolor{cgray}{RGB}{110,118,129}
\definecolor{clight}{RGB}{244,247,250}

\hypersetup{
  colorlinks=true,
  linkcolor=celblue,
  citecolor=celblue,
  urlcolor=celrust,
  pdftitle={TurboDecode: Ultra-Wide Speculative Decoding for Hybrid Recurrent Language Models},
  pdfauthor={Jesse Clark, Li Wan, Wentao Lu}
}

\titleformat{\section}{\sffamily\large\bfseries\color{celink}}{\thesection}{0.75em}{}
\titleformat{\subsection}{\sffamily\normalsize\bfseries\color{celink}}{\thesubsection}{0.6em}{}
\titleformat{\subsubsection}{\sffamily\normalsize\bfseries\color{celmuted}}{\thesubsubsection}{0.5em}{}
\titlespacing*{\section}{0pt}{14pt plus 3pt minus 2pt}{6pt plus 1pt}
\titlespacing*{\subsection}{0pt}{10pt plus 2pt minus 1pt}{4pt plus 1pt}

\renewcommand{\headrulewidth}{0.4pt}
\renewcommand{\headrule}{\hbox to\headwidth{\color{celline}\leaders\hrule height \headrulewidth\hfill}}
\fancypagestyle{firstpage}{
  \fancyhf{}
  \fancyfoot[C]{\small\sffamily\color{celmuted}\thepage}
  \renewcommand{\headrulewidth}{0pt}
}

\theoremstyle{plain}
\newtheorem{lemma}{Lemma}
\newtheorem{proposition}{Proposition}
\theoremstyle{remark}
\newtheorem{remark}{Remark}

\newcommand{\base}{\textsc{Base}}
\newcommand{\mtp}{\mbox{MTP-4}}
\newcommand{\dflash}{\mbox{DFlash2-8}}
\newcommand{\dash}{\mbox{DASH}}
\newcommand{\kref}{\mbox{DASH-16}}
\newcommand{\turbo}{\textsc{TurboDecode}}
\newcommand{\tcgdn}{\textsc{TC-GDN}}
\newcommand{\cgdn}{\textsc{CompactGDN}}
\newcommand{\tgdn}{\textsc{TreeGDN}}
\newcommand{\qfork}{\mbox{Q-FORK}}

\begin{document}
\thispagestyle{firstpage}

\noindent\begin{tikzpicture}
  \fill[celrust]  (0,0) rectangle (0.333\textwidth, 2.4pt);
  \fill[celochre] (0.333\textwidth,0) rectangle (0.666\textwidth, 2.4pt);
  \fill[celblue]  (0.666\textwidth,0) rectangle (\textwidth, 2.4pt);
\end{tikzpicture}

\vspace{10pt}
{\noindent\raggedright\sffamily\bfseries\LARGE\color{celink} TurboDecode: Ultra-Wide Speculative Decoding for Hybrid Recurrent Language Models\par}

\vspace{10pt}
{\noindent\sffamily\normalsize\bfseries\color{celink} Jesse Clark \quad Li Wan \quad Wentao Lu\par}
\vspace{2pt}
{\noindent\sffamily\small\color{celmuted} Celeris, San Francisco, CA, USA \quad\textbar\quad \texttt{jesse@celeris.ai}\par}

\vspace{12pt}
\noindent\begin{tikzpicture}
  \node[
    draw=celline,
    line width=0.8pt,
    fill=celpaper,
    rounded corners=4pt,
    inner sep=12pt,
    text width=\dimexpr\textwidth-24pt\relax,
    align=left
  ] {%
    {\sffamily\small\bfseries\color{celrust} ABSTRACT}\\[5pt]
    {\small\color{celink} Wide speculative verification ($K \gg 1$) is straightforward on KV-cache Transformers, where rollback decrements a length pointer, but breaks on hybrid matrix-state decoders such as Gated DeltaNet (GDN), where naive state-history storage requires $O(K d^2)$ memory and exceeds single-GPU HBM above $K{=}1{,}000$.
We establish a general rollback principle for rank-$r$ affine matrix-state recurrences: caching the $O(r d)$ post-projection update factors already computed during forward verification decouples every matrix entry on commit with zero cross-element reductions (\cgdn{}, $5.75\times$ faster commit than SGLang's ReplaySSM on GDN).
For ultra-wide widths ($K \le 1{,}664$), \tcgdn{} pairs chunkwise Tensor-Core WY verification with chunk-end checkpoints, bounding commit replay to $\le 63$ steps and making $K > 1{,}000$ verification feasible on hybrid recurrent decoders for the first time; a secondary drafting study compares intra-step \qfork{} splicing against inter-step switching across drafter widths.
On one NVIDIA B200 in high-reuse coding regimes ($\ge 40\%$ output overlap), \turbo{} reaches $10{,}323$\,tok/s mean decode on 300-issue SWE-bench Lite ($29.9\times$ vs.\ $K{=}1$) on Qwen3.6-35B-A3B and $15{,}039$\,tok/s mean end-to-end throughput ($48.8\times$) on Qwen4-35B-A3B, with unit-test parity verified on Qwen3.6 ($n{=}122$) and CanItEdit ($n{=}105$), $93.0\%$ AST-identity on Qwen4 SWE-Lite, and exact non-greedy rejection sampling ($12{,}808$\,tok/s E2E at $T{=}0.6$, $13{,}916$\,tok/s at $T{=}0.8$).
Code, kernels, and evaluation harnesses are released alongside this report.}%
  };
\end{tikzpicture}

\vspace{8pt}

\section{Introduction}
\label{sec:intro}

Hybrid Mixture-of-Experts (MoE) decoders combine linear-time recurrent Gated DeltaNet (GDN) layers~\citep{yang2025gated,gu2024mamba,dao2024transformers} with periodic attention layers~\citep{qwen2025qwen3}.
Two successive frontier open-weight models illustrate this architecture:
\textbf{Qwen3.6-35B-A3B} interleaves $30$ GDN layers with $10$ Grouped-Query Attention (GQA) layers and $256$ routed experts (NVFP4 weights, ${\approx}3.5$\,B active);
\textbf{Qwen4-35B-A3B}~\citep{radixark2026qwen4} replaces dense GQA with $10$ top-$k$ Qwen Sparse Attention (QSA) layers~\citep{yuan2025nsa} and adds Layer-2 Per-Layer Embeddings (PLE) plus $4$-stream Gated HyperConnections~\citep{zhu2025hyperconnections} across $80$ sublayers (${\approx}3.0$\,B active).
At batch size $1$ on one NVIDIA B200 GPU ($183.4$\,GiB HBM3e), sequential weight reads cap $K{=}1$ greedy decoding at $345.5$--$354.5$\,tok/s on Qwen3.6 and $307.3$\,tok/s on Qwen4.

Speculative decoding~\citep{leviathan2023fast,chen2023accelerating} amortizes weight reads by verifying $K$ candidate tokens in one target pass.
Block-diffusion drafters~\citep{chen2026dflash}---our 6-layer block-diffusion drafter \kref{} ($K_d{=}16$, built on DFlash) on Qwen3.6 and 5-layer \dflash{} ($K_d{=}8$) on Qwen4---raise cold throughput to $1{,}323$--$2{,}848$\,tok/s.
In software engineering, repository patching, and code editing~\citep{jimenez2024swebench,cassano2024canitedit,cursor2024instantapply}, however, $40\%$--$95\%$ of generated tokens repeat prompt spans verbatim, creating an opportunity for wide verification ($K \in [64, 1{,}664]$).

Scaling target-verified speculation to wide widths on hybrid GDN--MoE models hits three coupled walls:
\begin{enumerate}[leftmargin=1.3em,itemsep=1.5pt,topsep=2pt]
  \item \textbf{Recurrent rollback memory and latency.} Each GDN layer updates a $32{\times}128{\times}128$ matrix state per token. Materializing all $K$ intermediate BF16 states requires $O(K d^2)$ memory ($12.08$\,GB / $11.25$\,GiB per request at $K{=}384$, and $243.75$\,GiB across $S{=}5$ pool slots at $K_{\max}{=}1{,}664$, exceeding B200's $183.4$\,GiB HBM). Concurrent ReplaySSM~\citep{liou2026replayssm} caches $386$-float pre-recurrence inputs, but requires coupled warp reductions on commit and its SGLang verify kernel overflows SMEM above $K{=}32$, while serial warp recurrence stalls at $10.83$\,ms/30L at $K{=}768$.
  \item \textbf{Secondary wide-verification walls.} Profiling Qwen4 at $K{=}768$ exposes bottlenecks in Triton causal \texttt{conv1d} ($13.98$\,ms/30L), paged QSA scatter/gather ($10.52$\,ms/10L), $80$-stage HyperConnections ($1.47$\,ms), and FP32 softcap logits.
  \item \textbf{The edit-boundary stall.} Pure suffix lookup~\citep{saxena2023prompt,oliaro2025suffixdecoding} collapses to $K{=}1$ on novel edit tokens, while inter-step switching~\citep{wang2025efficientedit} pays an extra target forward pass per edit boundary.
\end{enumerate}

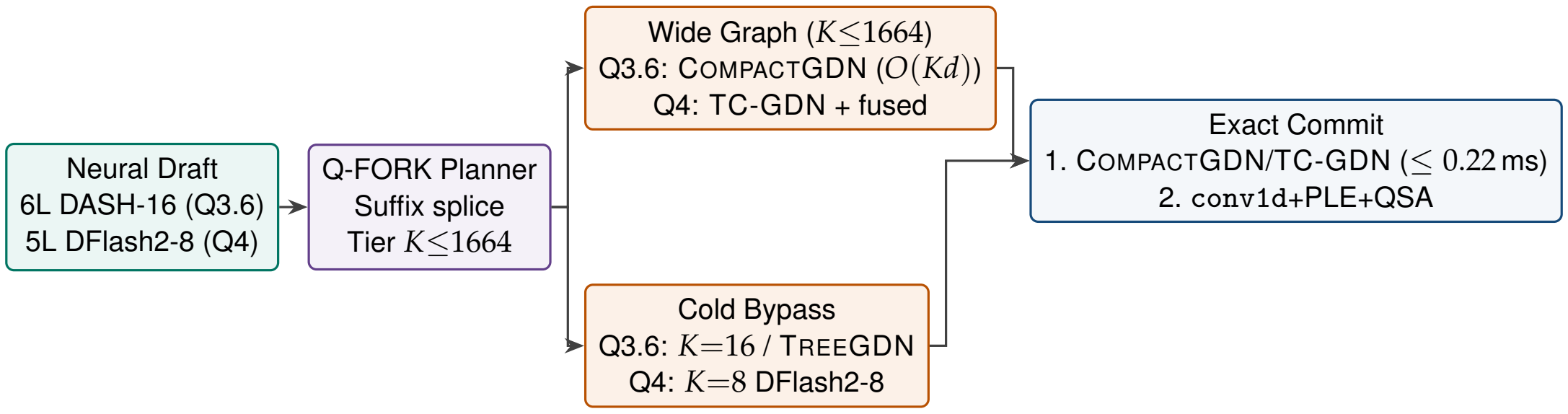
\begin{figure}[t]
\centering
\begin{tikzpicture}[
  font=\footnotesize\sffamily,
  box/.style={draw=cblue!80!black, fill=clight, rounded corners=2pt, minimum height=8.5mm, inner sep=3.5pt, align=center, semithick},
  kbox/.style={draw=cteal!85!black, fill=cteal!8, rounded corners=2pt, minimum height=8.5mm, inner sep=3.5pt, align=center, semithick},
  tbox/.style={draw=corange!85!black, fill=corange!9, rounded corners=2pt, minimum height=8mm, inner sep=3.5pt, align=center, semithick},
  pbox/.style={draw=cpurple!85!black, fill=cpurple!8, rounded corners=2pt, minimum height=8.5mm, inner sep=3.5pt, align=center, semithick},
  arr/.style={-{Stealth[length=1.8mm,width=1.4mm]}, semithick, draw=black!75}
]
  \node[kbox] (draft) {Neural Draft\\6L \kref{} (Q3.6)\\5L \dflash{} (Q4)};
  \node[pbox, right=2.6mm of draft] (plan) {\qfork{} Planner\\Suffix splice\\Tier $K{\le}1664$};
  \node[tbox, above right=1.2mm and 3.0mm of plan] (wide) {Wide Graph ($K{\le}1664$)\\Q3.6: \cgdn{} ($O(Kd)$)\\Q4: \tcgdn{} + fused};
  \node[tbox, below right=1.2mm and 3.0mm of plan] (cold) {Cold Bypass\\Q3.6: $K{=}16$ / \tgdn{}\\Q4: $K{=}8$ \dflash{}};
  \node[box, right=3.0mm of wide, yshift=-8.5mm] (commit) {Exact Commit\\1.\ \cgdn{}/\tcgdn{} ($\le 0.22$\,ms)\\2.\ \texttt{conv1d}+PLE+QSA};

  \draw[arr] (draft) -- (plan);
  \draw[arr] (plan.east) -- ++(1.5mm,0) |- (wide.west);
  \draw[arr] (plan.east) -- ++(1.5mm,0) |- (cold.west);
  \draw[arr] (wide.east) -- ++(1.5mm,0) |- (commit.west);
  \draw[arr] (cold.east) -- ++(1.5mm,0) |- (commit.west);
\end{tikzpicture}
\caption{Unified \turbo{} pipeline spanning \textbf{Qwen3.6-35B-A3B} ($K{\le}384$) and \textbf{Qwen4-35B-A3B} ($K{\le}1{,}664$) on one NVIDIA B200 GPU.}
\label{fig:arch}
\end{figure}

We present \turbo{} (Figure~\ref{fig:arch}), whose primary contribution is making wide speculative verification ($K > 1{,}000$) feasible for the first time on hybrid matrix-state decoders via two rollback mechanisms inside SGLang~\citep{zheng2024sglang}:
\begin{itemize}[leftmargin=1.3em,itemsep=1.5pt,topsep=2pt]
  \item \textbf{Rollback principles (\cgdn{} \& \tcgdn{}; \S\ref{sec:gdn}):} For any rank-$r$ affine recurrence whose forward pass materializes its state-dependent projection (delta-rule layers $r{=}1$ and RWKV-7 DPLR $r{=}2$), Lemma~\ref{lem:rank1}(a) shows that caching the post-projection $O(rd)$ update factors eliminates cross-element reductions on commit ($1.50\times$ smaller than ReplaySSM on GDN, $5.75\times$ faster commit; $1.65\times$ pure representation gain in a matched C++ scaffold). For $K \in \{128..1{,}664\}$, \tcgdn{} pairs chunkwise Tensor-Core WY verification~\citep{yang2024parallelizing} ($B{=}64$) with chunk-end checkpoints ($O((K/B) d^2)$, $817.9$\,MB at $K{=}1{,}664$) and a closed-form latency crossover $K^*{=}166.2$, cutting $K{=}768$ GDN verify $4.85\times$ ($10.83 \to 2.23$\,ms) and bounding rollback to $\le 63$ steps ($\le 0.223$\,ms). We validate kernel portability across Qwen Gated DeltaNet, non-Qwen \texttt{delta\_net-1.3B-100B}, and RWKV-7-1.5B rank-2 DPLR layer shapes ($8.14$--$15.33\times$ vs.\ our input-replay kernel).
  \item \textbf{Supporting kernel fusion (\S\ref{sec:kernels}):} Fusing \texttt{conv1d}, $M{=}128$ QSA, HyperConnections, and raw-BF16 argmax cuts 40-layer Qwen4 $K{=}768$ verify $2.83\times$ ($49.69 \to 17.53$\,ms).
  \item \textbf{Secondary drafting-policy study (\qfork{}, \S\ref{sec:qfork}):} \qfork{} splices neural drafts and suffix continuations within one verification pass, adding $+12.5\%$ ($1.12\times$) over suffix-only on Qwen4 SWE-bench Lite ($n{=}300$) and $2.16\times$ on CanItEdit ($n{=}105$). Comparing against inter-step switching reveals a drafter-width trade-off: \qfork{} leads by $1.10$--$1.12\times$ decode on Qwen3.6 ($K_d{=}16$), whereas inter-step switching edges out \qfork{} by ${\approx}8\%$ on Qwen4's narrower $K_d{=}8$ edit-density sweep.
  \item \textbf{Regime and failure analysis (\S\ref{sec:exp}):} Across $1{,}706$ Qwen3.6 public items and Qwen4 public/internal suites, we separate what the rollback engine carries from what \qfork{} adds and report four regressions (\S\ref{sec:regressions}).
\end{itemize}

Proofs, per-task breakdowns, scaling sweeps, our compiled kernel audit, and a cross-vendor AMD Instinct MI325X port appear in Appendices~\ref{app:proofs}--\ref{app:amd_mi325x}.

\section{Background and Related Work}
\label{sec:bg}

\paragraph{Hybrid GDN--Attention MoE Decoders.}
An $L$-layer hybrid decoder partitions token-mixing blocks into Gated DeltaNet layers $\mathcal{L}_{\text{GDN}}$ ($30$ in Qwen3.6 and Qwen4) and attention layers $\mathcal{L}_{\text{Attn}}$ ($10$ GQA in Qwen3.6; $10$ QSA in Qwen4).
Each GDN layer applies a causal 4-tap depthwise convolution $\tilde{\mathbf{x}}_t = \operatorname{SiLU}(\sum_{r=0}^3 \mathbf{w}_r \odot \mathbf{x}_{t-r})$, L2-normalizes queries and unit-norm keys ($\|\mathbf{k}_{t,g}\|_2 = 1$), and updates matrix state $\mathbf{H}_{t,h} \in \mathbb{R}^{d_v \times d_k}$ ($d_k{=}d_v{=}128$, $H_v{=}32$) via the gated delta rule~\citep{yang2024parallelizing,yang2025gated}:
\begin{equation}
\begin{aligned}
  \mathbf{u}_{t,h} &= \beta_{t,h} \bigl(\mathbf{v}_{t,h} - g_{t,h} \mathbf{H}_{t-1,h}\mathbf{k}_{t,g}\bigr), \\
  \mathbf{H}_{t,h} &= g_{t,h} \mathbf{H}_{t-1,h} + \mathbf{u}_{t,h} \mathbf{k}_{t,g}^\top, \quad
  \mathbf{o}_{t,h} = \mathbf{H}_{t,h} \tilde{\mathbf{q}}_{t,g},
\end{aligned}
\label{eq:gdn}
\end{equation}
where $g_{t,h} \in (0, 1]$ and $\beta_{t,h} \in (0, 1)$.
Qwen4-35B-A3B~\citep{radixark2026qwen4} adds three subsystems beyond Qwen3.6: (i)~\emph{Qwen Sparse Attention} (QSA), where an FP8 lightning indexer selects top-$k{=}2{,}048$ positions over $4$-token compressed KV blocks ($H_q{=}16, H_{kv}{=}2, d{=}256$)~\citep{yuan2025nsa}; (ii)~\emph{Layer-2 Per-Layer Embeddings} (PLE) with stateful $9$-tap \texttt{ShortConvPool} and $2$-gram \texttt{NGramPool} caches; and (iii)~\emph{4-stream Gated HyperConnections}~\citep{zhu2025hyperconnections} across $80$ sublayers.
Under greedy verification ($T{=}0$) of candidate chain $(\hat{x}_1,\dots,\hat{x}_K)$ with $\hat{x}_1 = x_p$ and $y_t = \arg\max \text{logits}_t$, the accepted prefix length is $\tau_K = \min(\{t \in [1, K{-}1] : \hat{x}_{t+1} \neq y_t\} \cup \{K\})$, emitting $(\hat{x}_2,\dots,\hat{x}_{\tau_K}, y_{\tau_K})$ and committing all stateful subsystems to step $\tau_K$; under stochastic sampling ($T{>}0$), exact rejection sampling~\citep{leviathan2023fast} replaces the acceptance rule while reusing the identical $\tau_K$-indexed commit.

\paragraph{Speculative Decoding and Recurrent Rollback.}
Neural drafters include Medusa~\citep{cai2024medusa}, Eagle~\citep{li2024eagle,li2025eagle3}, tree verifiers~\citep{miao2024specinfer,chen2024sequoia}, and block-diffusion drafters such as DFlash~\citep{chen2026dflash}.
Training-free prompt lookup---Prompt Lookup~\citep{saxena2023prompt}, REST~\citep{he2024rest}, Lookahead~\citep{fu2024break}, and SuffixDecoding~\citep{oliaro2025suffixdecoding}---stalls at novel edit tokens, whereas EfficientEdit~\citep{wang2025efficientedit} and Cursor Instant Apply~\citep{cursor2024instantapply} alternate neural and copy steps across separate target passes.
For hybrid state-space models~\citep{gu2024mamba,wang2024mambainllama,pan2025marconi}, concurrent \textbf{ReplaySSM}~\citep{liou2026replayssm} caches pre-recurrence input tuples ($386$ floats/head) and replays the recurrence on commit.
Unlike ReplaySSM, \cgdn{} caches post-projection rank-1 tuples ($257$ floats/head, eliminating coupled $\mathbf{H}_{t-1}\mathbf{k}_t$ warp reductions on commit), and \tcgdn{} pairs Tensor-Core WY chunking with chunk-end checkpoints for $K \le 1{,}664$.

\section{Method}
\label{sec:method}

\subsection{General Matrix-State Rollback: \cgdn{} and \tcgdn{}}
\label{sec:gdn}

Table~\ref{tab:arch_rollback} summarizes rollback cost across five matrix-state architectures in the rank-$r$ affine recurrence class
\begin{equation}
  \mathbf{H}_{t,h} = \mathbf{H}_{t-1,h}\operatorname{diag}(\mathbf{w}_{t,h}) + \sum_{j=1}^{r} \mathbf{u}_{j,t,h}\,\mathbf{k}_{j,t,h}^\top.
  \label{eq:general_rankr}
\end{equation}
Crucially, the two mechanisms have distinct scopes: \cgdn{}'s reduction-elimination advantage applies to \emph{state-dependent} recurrences---delta-rule layers ($r{=}1$, Gated DeltaNet and DeltaNet) and RWKV-7 DPLR~\citep{peng2025rwkv7} ($r{=}2$, $\mathbf{S}_t = \mathbf{S}_{t-1}\operatorname{diag}(\mathbf{w}_t) - (\mathbf{S}_{t-1}\hat{\boldsymbol{\kappa}}_t)\mathbf{b}_t^\top + \mathbf{v}_t\mathbf{k}_t^\top$)---where forward verification already computes the state-dependent projection, whereas \tcgdn{}'s chunk-end checkpointing generalizes across all five families (including GLA and Mamba-2 SSD~\citep{dao2024transformers}, whose updates already lack state-dependent reductions).

\begin{lemma}[Zero-Overhead Rank-$r$ Rollback Sufficiency and Survival Bound]
\label{lem:rank1}
(a)~In any rank-$r$ recurrence of form~\eqref{eq:general_rankr} where one or more update vectors $\mathbf{u}_{j,t,h}$ depend linearly on $\mathbf{H}_{t-1,h}$ (e.g., $\mathbf{u}_{t,h} = \beta_{t,h}(\mathbf{v}_{t,h} - g_{t,h}\mathbf{H}_{t-1,h}\mathbf{k}_{t,g})$ for GDN at $r{=}1$, or $\mathbf{u}_{1,t,h} = -\mathbf{S}_{t-1,h}\hat{\boldsymbol{\kappa}}_{t,h}$ for RWKV-7 DPLR at $r{=}2$), those projected vectors are already materialized during forward verification at zero extra FLOPs. Caching $\{(\mathbf{w}_{t,h}, \{\mathbf{u}_{j,t,h}, \mathbf{k}_{j,t,h}\}_{j=1}^r)\}_{t=1}^{\tau_K}$ plus the $(W{-}1)$-token pre-convolution tail replaces ReplaySSM's coupled state-dependent reduction during commit with independent element-wise updates in Eq.~\eqref{eq:general_rankr}.
(b)~On any prefix-consistent candidate chain extended from $K_1$ to $K_2 > K_1$, $\mathbb{E}[\tau_{K_2} - \tau_{K_1}] \le P(\tau_{K_1}{=}K_1)(K_2 - K_1)$.
\end{lemma}

\begin{table}[t]
\centering
\caption{Per-token, per-head rollback storage across rank-$r$ matrix-state architectures ($d_k{=}d_v{=}d$, $B{=}64$). \tcgdn{} lists chunk-checkpoint storage (tail replay reuses the forward-pass activations already held for verification; its primary advantage over \cgdn{} is bounded $\le 63$-step commit latency). Gated DeltaNet, DeltaNet, and RWKV-7 shapes are benchmarked in \S\ref{sec:exp}; GLA and Mamba-2 are analytical.}
\label{tab:arch_rollback}
\scriptsize
\setlength{\tabcolsep}{2.6pt}
\begin{tabular}{@{}lccc@{}}
\toprule
\textbf{Architecture ($r$)} & \textbf{ReplaySSM} & \textbf{\cgdn{}} & \textbf{\tcgdn{}} \\
\midrule
Gated DeltaNet ($1$) & $3d{+}2$ (red.) & $2d{+}1$ (no red.) & $d^2/B$ ($\le 63$) \\
DeltaNet ($1$) & $3d{+}1$ (red.) & $2d$ (no red.) & $d^2/B$ ($\le 63$) \\
RWKV-7 DPLR ($2$) & $5d$ (red.) & $5d$ (no red.) & $d^2/B$ ($\le 63$) \\
GLA ($1$, analyt.) & $3d$ (no red.) & $3d$ (no red.) & $d^2/B$ ($\le 63$) \\
Mamba-2 ($1$, an.) & $2d{+}2$ (no red.) & $2d{+}1$ (no red.) & $d^2/B$ ($\le 63$) \\
\bottomrule
\end{tabular}
\end{table}

\paragraph{Post-Projection Rank-1 \cgdn{} ($K \le 384$, $O(K d)$ Memory).}
Materializing all $K$ intermediate $128{\times}128$ BF16 states across $L{=}30$ GDN layers and $H_v{=}32$ heads requires $12.08$\,GB ($11.25$\,GiB) per request at $K{=}384$.
Exploiting Lemma~\ref{lem:rank1}(a), \cgdn{} caches only the $257$-float FP32 tuple $(g_{t,h}, \mathbf{k}_{t,g}, \mathbf{u}_{t,h})$ per token and head ($1{,}028$\,B vs.\ $32{,}768$\,B, $31.88\times$ smaller than full states and $1.50\times$ smaller than ReplaySSM's $386$-float input tuple).
Because every matrix entry $(r,j)$ evolves independently with zero warp reductions, 30-layer commit drops $5.75\times$ vs.\ SGLang's ReplaySSM commit kernel ($1.574 \to 0.274$\,ms; $0.147$\,ms with a $t{=}192$ midpoint checkpoint; Table~\ref{tab:replay_commit}).
An optional FP32 shadow state suppresses BF16 rounding drift, and a $128$\,KB SMEM tree kernel (\tgdn{}) supports $K{=}32$ 5-branch cold trees ($-29.4\%$ cold steps).

\paragraph{Tensor-Core WY Checkpointing (\tcgdn{}, $K \le 1{,}664$, $O((K/B) d^2)$ Memory).}
At $K{=}768$--$1{,}664$, serial recurrence stalls ($10.83$\,ms/30L at $K{=}768$) and $S{=}5$ naive pool slots require $243.75$\,GiB ($> 183.4$\,GiB HBM).
\tcgdn{} combines chunkwise Tensor-Core WY parallelization~\citep{yang2024parallelizing} ($B{=}64$) with chunk-end checkpoints $\{\mathbf{H}_{mB}\}_{m=1}^{K/B}$ ($817.9$\,MB at $K_{\max}{=}1{,}664$; $1.48$\,GB total workspace).
On commit, \texttt{commit\_wy\_tail} loads $\mathbf{H}_{m^*B}$ ($m^* = \lfloor \tau_K / B \rfloor$) and replays at most $r = \tau_K \bmod 64 \le 63$ steps in $\le 0.223$\,ms/30L, cutting $K{=}768$ GDN verify $4.85\times$ ($10.83 \to 2.23$\,ms) and enabling $K > 1{,}000$ verification on a single GPU for the first time.

\begin{proposition}[Memory, Arithmetic Intensity, and Closed-Form Checkpoint Trade-off]
\label{prop:wy_ckpt}
For width $K$ divisible by $B$ across $L$ recurrent layers, $H_v$ heads, $S$ pool slots, state width $b_s$ bytes, and $c_r d$-element tuple width $b_t$ bytes:
(a)~\cgdn{} compresses per-request rollback memory from $O(K L H_v d^2)$ to $O(K L H_v c_r d)$ by $\frac{b_s\, d^2}{b_t c_r d}$ ($31.88\times$ for GDN with $b_s{=}2, b_t{=}4, d{=}128, c_r d{=}257$; $6.40\times$ for FP32 RWKV-7 with $d{=}64, c_r{=}5$).
(b)~\tcgdn{} stores $K/B$ chunk checkpoints, reducing pool memory by $S \cdot B$ ($320\times$ at $S{=}5, B{=}64$), raising recurrence arithmetic intensity from $O(1)$ to $\Theta(B)$ FLOPs/byte, and bounding commit replay to $r = \tau_K \bmod B \le B{-}1$ steps.
(c)~Because \texttt{commit\_wy\_tail} reuses the forward-pass input activations already resident for verification, \tcgdn{}'s dedicated rollback buffer is the chunk-checkpoint pool $M_{\text{ck}}(K,B) = \frac{K}{B} d^2 b_s$, trading $O(1/B)$ checkpoint memory against worst-case commit latency $T_{\text{ck}}(B) = t_{\text{load}} + (B{-}1)t_{\text{step}}$; we set $B{=}64$ to match the Tensor-Core WY tile size. Equating $T_{\text{ck}}(B)$ to uncheckpointed $T_{\text{lin}}(K) = K t_{\text{step}}$ yields the closed-form crossover $K^* = (B{-}1) + t_{\text{load}}/t_{\text{step}}$: plugging in our measured Qwen4 B200 parameters ($t_{\text{step}}{=}1.33\,\mu\text{s/tok}$, $t_{\text{load}}{=}0.137$\,ms, $T_{\text{ck}}(64){=}0.221$\,ms) predicts $K^*{=}166.2$, matching the measured $K{=}128 \to 256$ crossover in Figure~\ref{fig:scaling_density}.
\end{proposition}

\begin{proposition}[State-Rounding Contraction]
\label{prop:bf16}
Under $\|\mathbf{k}_t\|_2{=}1$ and $\beta_t, g_t \in (0, 1]$, a state perturbation $\mathbf{E}_{c_1}$ at step $c_1$ propagates non-expansively under Eq.~\eqref{eq:gdn}:
\begin{equation}
\begin{aligned}
  &\|\tilde{\mathbf{H}}_{c_2} - \mathbf{H}_{c_2}\|_F
  \le \Bigl(\prod_{t=c_1+1}^{c_2} g_t\Bigr)\|\mathbf{E}_{c_1}\|_F \\
  &\quad + c \cdot u_{\text{FP32}} \sum_{t=c_1+1}^{c_2} \bigl(\|\mathbf{H}_{t-1}\|_F + \|\mathbf{v}_t\|_2\bigr)
\end{aligned}
\end{equation}
for unit roundoff $u_{\text{FP32}}{=}2^{-24}$ and a small constant $c$.
\end{proposition}

\begin{remark}[Empirical Numerical Accuracy]
Across 30 Qwen4 GDN layers on B200, \tcgdn{} verify and \texttt{commit\_wy\_tail} match sequential $K{=}1$ within $\max|\Delta\mathbf{o}|_\infty = 6.1{\times}10^{-5}$ and $\max|\Delta\mathbf{H}|_\infty \le 9.8{\times}10^{-4}$ in BF16 (proofs and 4-subsystem rollback invariants in Appendix~\ref{app:proofs}).
\end{remark}

\subsection{Supporting Wide-Verification Kernel Fusion}
\label{sec:kernels}

To expose \cgdn{}/\tcgdn{} gains end-to-end on Qwen4 (10 captured CUDA Graph tiers $K \in \{8, 64..1{,}664\}$), we fuse five secondary bottlenecks (Figure~\ref{fig:reuse_xray} right; audit in Appendix Table~\ref{tab:kernel_audit}): C-contiguous \texttt{conv1d} ($13.98 \to 0.64$\,ms/30L, $21.9\times$), $M{=}128$ unified QSA GQA ($10.52 \to 1.13$\,ms/10L, $9.32\times$), register-resident 80-stage HyperConnections ($1.47 \to 0.87$\,ms), raw-BF16 softcap argmax ($0.37 \to 0.15$\,ms), cutting 40-layer Qwen4 $K{=}768$ forward verify $2.83\times$ ($49.69 \to 17.53$\,ms), and a zero-sort streaming Triton rejection sampler (\texttt{\_cand\_reject\_stats}) for $T{>}0$ that computes per-row $(p_{\text{cand}}, s_{>}, p_{\max}, n_{>})$ in one BF16 pass and filters only the single rejected bonus row ($16.42 \to 0.90$\,ms at $K{=}768$, $18.2\times$; $33.01 \to 1.15$\,ms at $K{=}1{,}664$, $28.7\times$).

\begin{figure}[t]
\centering
\begin{tikzpicture}
\begin{axis}[
  name=axr,
  width=0.41\textwidth,
  height=3.6cm,
  xlabel={Output-to-Prompt Token Reuse (\%)},
  ylabel={Qwen3.6 Decode (tok/s)},
  xtick={0,40,70,90,100},
  ymin=0, ymax=18000,
  xlabel style={font=\footnotesize},
  ylabel style={font=\footnotesize},
  tick label style={font=\scriptsize},
  legend style={font=\scriptsize, at={(0.03,0.97)}, anchor=north west, draw=black!25, fill=white},
  grid=major,
  grid style={dashed, gray!30}
]
  \addplot[color=cteal!90!black, mark=*, thick] coordinates {(0,1684) (40,2494) (70,4794) (90,7113) (100,16512)};
  \addplot[color=cblue!85!black, mark=square*, thick, dashed] coordinates {(0,1684) (40,1891) (70,2912) (90,3347) (100,3640)};
  \legend{\turbo{} ($K{\le}384$), \kref{} ($K_d{=}16$)}
\end{axis}
\begin{axis}[
  at={(axr.south east)},
  xshift=2.5cm,
  width=0.41\textwidth,
  height=3.6cm,
  ybar stacked,
  bar width=14pt,
  enlarge x limits=0.25,
  ylabel={Qwen4 40L $K{=}768$ (ms)},
  symbolic x coords={Base,TCGDN,Opt768,Full},
  xtick=data,
  xticklabels={Base,TC,+CQ,Full},
  ymin=0, ymax=56,
  xlabel style={font=\footnotesize},
  ylabel style={font=\footnotesize},
  tick label style={font=\scriptsize},
  legend style={font=\scriptsize, at={(0.5,1.03)}, anchor=south, legend columns=2, draw=black!25, fill=white},
  grid=major,
  grid style={dashed, gray!30}
]
  \addplot[fill=cblue!75, draw=cblue!90!black] coordinates {(Base,10.83) (TCGDN,2.23) (Opt768,2.23) (Full,2.23)};
  \addplot[fill=corange!75, draw=corange!90!black] coordinates {(Base,13.98) (TCGDN,13.98) (Opt768,2.21) (Full,0.64)};
  \addplot[fill=cpurple!70, draw=cpurple!90!black] coordinates {(Base,10.52) (TCGDN,10.52) (Opt768,5.24) (Full,1.13)};
  \addplot[fill=cgray!45, draw=cgray!80!black] coordinates {(Base,14.36) (TCGDN,14.36) (Opt768,14.36) (Full,13.53)};
  \legend{30L GDN,30L \texttt{conv1d},10L QSA,MoE+HC+PLE}
\end{axis}
\end{tikzpicture}
\caption{\textbf{Left:} Output-reuse regime sweep on a $2{,}951$-token module (Qwen3.6-35B-A3B, Appendix Table~\ref{tab:scaling_conc}): \turbo{} matches \kref{} at $0\%$ reuse and separates sharply above $40\%$ ($4.54\times$ at $100\%$). \textbf{Right:} Measured B200 40-layer $K{=}768$ verify latency on Qwen4-35B-A3B ($49.69 \to 17.53$\,ms, $2.83\times$; \texttt{TC}: +\tcgdn{}, \texttt{+CQ}: +fused \texttt{conv1d}/QSA).}
\label{fig:reuse_xray}
\end{figure}
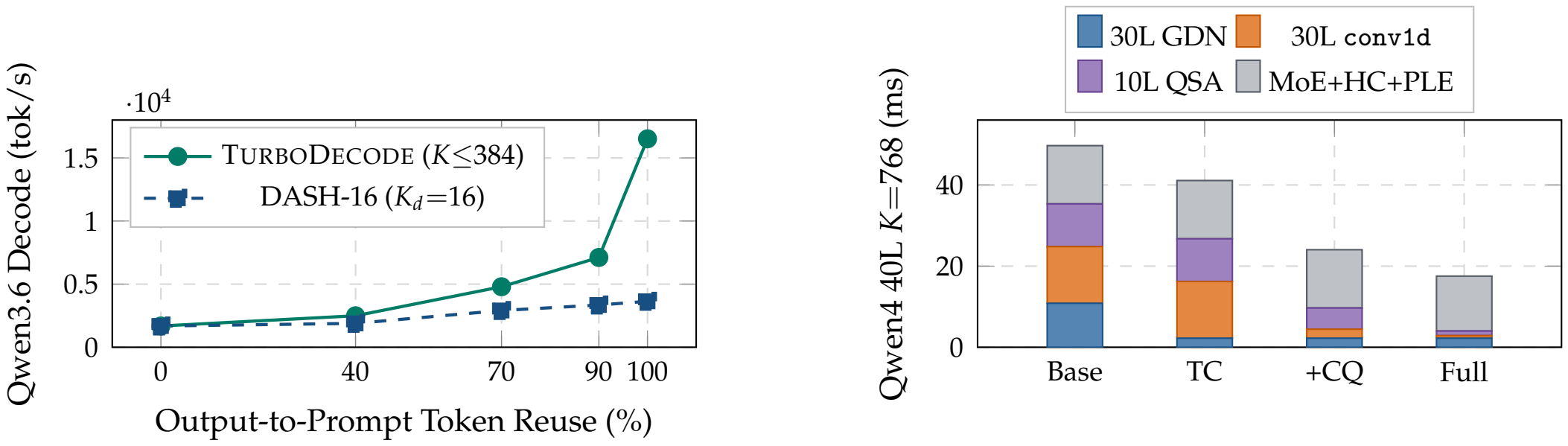

\subsection{Secondary Drafting Policy: Intra-Step \qfork{}}
\label{sec:qfork}

\qfork{} composes a hybrid draft vector inside a \emph{single} wide verification pass: on Qwen3.6 (\kref{} $K_d{=}16$), a single-block planner walks the $15{\times}16{\times}16$ shortlist lattice up to the first confidence drop and splices post-edit suffix continuations into $K \in \{32, 192, 384\}$; on Qwen4 (\dflash{} $K_d{=}8$), \qfork{} pairs a $0.51$\,ms C++ rolling-hash indexer with cursor-windowed short $n$-grams ($n \in \{5,4,3\}$) gated by neural agreement and a zero-sync cold bypass ($<220$ prompt tokens or hunk $\le 24$).

\section{Experiments}
\label{sec:exp}

\subsection{Setup, Metrics, and Benchmarks}
\label{sec:setup}

All main experiments run on one NVIDIA B200 GPU ($183.4$\,GiB HBM3e) inside SGLang~\citep{zheng2024sglang} at greedy $T{=}0$ (plus non-greedy exact rejection sampling at $T \in \{0.6, 0.8\}, p{=}0.95$ on Qwen4) with cross-request session caching disabled (\texttt{TURBO\_SESSION\_RING=0}).
We report \textbf{E2E tok/s} ($N_{\text{out}}/(t_{\text{end}}-t_{\text{req}})$), \textbf{Decode tok/s} ($(N_{\text{out}}-1)/(t_{\text{end}}-t_{\text{prefill}})$), and \textbf{Stream tok/s} ($(N_{\text{out}}-1)/(t_{\text{last}}-t_{\text{first}})$, which exceeds Decode tok/s when the first wide step commits $a_1 \gg 1$ tokens).
\textbf{Bit-identity} denotes whole-output exact equality against the named reference.

On \textbf{Qwen3.6-35B-A3B}, we evaluate $1{,}706$ unique items across seven public benchmarks: SWE-bench Lite~\citep{jimenez2024swebench} ($n{=}300$, bugfix and Fast-Apply, with an ${\approx}3{,}700$-token window cap around the patched hunk), CanItEdit~\citep{cassano2024canitedit} ($n{=}105$), HumanEval~\citep{chen2021humaneval} ($n{=}164$), MBPP-Sanitized~\citep{austin2021mbpp} ($n{=}257$), LiveCodeBench v6~\citep{jain2025livecodebench} ($n{=}175$), Aider Polyglot~\citep{gauthier2024aider} ($n{=}225$), and Spec-Bench~\citep{xia2024specbench} ($n{=}480$).
On \textbf{Qwen4-35B-A3B}, we evaluate public CanItEdit ($n{=}105$) and 300-issue SWE-bench Lite Fast-Apply with a $32{,}000$-character source-file input cap (about one-third of larger repository files are input-truncated at $32\text{K}$ characters, leaving $204/300$ Stock $K{=}1$ and $205/300$ \turbo{} outputs parsing as standalone Python, with $200/300$ parsing in both) and a $16{,}384$-token output cap ($293/300$ finish before the output cap under Stock $K{=}1$), plus non-greedy exact rejection sampling ($T \in \{0.6, 0.8\}, p{=}0.95$) and internal suites in Appendix~\ref{app:tables}.

\subsection{Public Benchmarks on Qwen3.6-35B-A3B}
\label{sec:qwen36}

\begin{table}[t]
\centering
\caption{Full-split public benchmark results on \textbf{Qwen3.6-35B-A3B} (NVFP4, single B200, greedy $T{=}0$, $1{,}706$ unique items). Shipped BF16 \turbo{} ($K{\le}384$) is compared against stock $K{=}1$ (\base{}) and our 6-layer block-diffusion drafter \kref{} ($K_d{=}16$).}
\label{tab:qwen36_public}
\footnotesize
\setlength{\tabcolsep}{3.5pt}
\begin{tabular}{@{}lrrrrl@{}}
\toprule
\textbf{Benchmark (Qwen3.6)} & \textbf{$n$} & \textbf{\base{}} & \textbf{\kref{}} & \textbf{\turbo{} Dec} & \textbf{Accuracy \& Bit-ID} \\
\midrule
SWE-Lite (bugfix) & 300 & 345.5$^*$ & 3,078 & \textbf{10,323} ($29.9\times$) & $n{=}122$: 19 BF16 / 20 FP32 vs.\ 20 \base{} \\
SWE-Lite (Fast-Apply) & 300 & 345.6$^*$ & 3,521 & \textbf{11,227} ($32.5\times$) & 6,572 E2E$^\dagger$; $n{=}122$: 79/122 all ($0$ d.) \\
CanItEdit (all / $\ge 750$) & 105 & 353.9 & 3,230 & \textbf{3,393 / 4,858} & \kref{} 70/105 vs.\ \turbo{} 71/105 \\
HEval / MBPP-San. & 164/257 & 354.5 & \textbf{2,848/2,592} & 2,814 / 2,452 & 66.5\%/80.9\%; 421/421 bit-id.\ vs.\ \kref{} \\
LCB v6 / Aider Poly. & 175/225 & 353.0 & \textbf{1,661/1,940} & 1,643 / 1,899 & LCB 41.1$\to$41.7\%; Aider Py 11/34 \\
Spec-Bench ($560$ turns) & 480 & 354.5 & \textbf{1,423} & 1,391 ($3.9\times$) & 96.6\% bit-id.\ vs.\ \kref{} \\
\bottomrule
\multicolumn{6}{@{}l}{\scriptsize $^*$Measured on $n{=}50$ $bs{=}1$ \base{} subset. $^\dagger$Via \texttt{sglang.benchmark.serving} ($1.80\times$ vs.\ $bs{=}32$ \base{} aggregate).}
\end{tabular}
\end{table}

\begin{table}[t]
\centering
\caption{Matched policy ablation on Qwen3.6-35B-A3B inside one shared worker with \texttt{--fp32-gdn-state} (Table~\ref{tab:qwen36_public} runs shipped BF16 default on separate servers).}
\label{tab:qfork_policy}
\scriptsize
\setlength{\tabcolsep}{3.5pt}
\begin{tabular}{@{}llrrr@{}}
\toprule
\textbf{Suite ($n$)} & \textbf{Policy} & \textbf{Dec} & \textbf{E2E} & \textbf{Tests} \\
\midrule
SWE Fast & \kref{} ($K{=}16$) & 3,458 & 2,854 & 45/50 \\
($n{=}50$) & SuffixDecoding & 6,887 & 4,876 & 45/50 \\
 & Inter-step switch & 9,472 & 5,907 & 45/50 \\
 & \textbf{\qfork{} (\turbo{})} & \textbf{10,614} & \textbf{6,407} & \textbf{45/50} \\
\midrule
CanItEdit & \kref{} ($K{=}16$) & 2,923 & \textbf{1,743} & 64/105 \\
($n{=}105$) & SuffixDecoding & 1,487 & 934 & 65/105 \\
 & Inter-step switch & 3,183 & 1,742 & \textbf{67/105} \\
 & \textbf{\qfork{} (ablation)} & \textbf{3,517} & 1,714 & 63/105 \\
\bottomrule
\end{tabular}
\end{table}

\begin{table}[t]
\centering
\caption{30-layer GDN commit latency ($c{=}1..384$) on B200 vs.\ SGLang's standalone ReplaySSM commit kernel~\citep{liou2026replayssm}.}
\label{tab:replay_commit}
\scriptsize
\setlength{\tabcolsep}{2.2pt}
\begin{tabular}{@{}lrrr@{}}
\toprule
\textbf{30L Commit Kernel} & \textbf{Mean} & \textbf{Max} & \textbf{Speedup} \\
\midrule
SGLang ReplaySSM & $1.574$\,ms & $3.132$\,ms & $1.00\times$ \\
C++: input tuple & $1.064$\,ms & $2.108$\,ms & $1.48\times$ \\
C++: rank-1 tuple & $0.644$\,ms & $1.269$\,ms & $2.44\times$ \\
\cgdn{} (1/2-ck) & \textbf{0.274/0.147} & \textbf{0.527/0.273} & \textbf{5.75/10.7$\times$} \\
\tcgdn{} \texttt{wy\_tail} & \textbf{0.112\,ms} & \textbf{0.223\,ms} & ($K{=}768$) \\
\bottomrule
\end{tabular}
\end{table}

Tables~\ref{tab:qwen36_public}--\ref{tab:replay_commit} summarize Qwen3.6-35B-A3B:
on SWE-bench Lite ($n{=}300$), \turbo{} averages $10{,}323$\,tok/s bugfix decode ($29.9\times$) and $11{,}227$\,tok/s Fast-Apply ($32.5\times$, $6{,}572$\,tok/s E2E).
In matched policy tests (Table~\ref{tab:qfork_policy}), \qfork{} beats SuffixDecoding by $1.54\times$ on SWE Fast-Apply and $2.37\times$ decode-only on CanItEdit ($1.84\times$ E2E), with a modest $1.10$--$1.12\times$ decode edge over inter-step switching (CanItEdit E2E $1{,}714$ vs.\ $1{,}742$\,tok/s).
On cold suites, \turbo{} matches \kref{} within $1$--$5\%$ ($421/421$ bit-identical on HumanEval+MBPP-Sanitized; $96.6\%$ on Spec-Bench).
In Table~\ref{tab:replay_commit}, \cgdn{} cuts 30-layer commit $5.75\times$ vs.\ SGLang's ReplaySSM commit kernel ($1.65\times$ pure rank-1 representation gain in a matched C++ scaffold).
At $c{=}32$ concurrency (Appendix Table~\ref{tab:scaling_conc}), \turbo{} leads $bs{=}32$ \base{} on SWE Fast-Apply aggregate ($6{,}498$ vs.\ $3{,}644$\,tok/s), while $bs{=}32$ \base{} wins on cold HumanEval aggregate ($1{,}404$ vs.\ $713$\,tok/s).

\subsection{Public Benchmarks on Qwen4-35B-A3B and Cross-Architecture Generality}
\label{sec:qwen4}

\begin{table}[t]
\centering
\caption{Public benchmark results on \textbf{Qwen4-35B-A3B} (NVFP4, single B200): greedy $T{=}0$ on full \textbf{CanItEdit} ($n{=}105$) and \textbf{SWE-bench Lite Fast-Apply} ($n{=}300$, $16{,}384$-token cap; $293/300$ finish before cap under $K{=}1$), plus non-greedy exact rejection sampling ($p{=}0.95$, SWE-Lite $n{=}50$ subset and CanItEdit $n{=}105$). \emph{Suffix-only} runs on \tcgdn{} (isolating \qfork{}); \emph{Unckpt.\ replay} swaps our ReplaySSM-style commit into \tcgdn{}.}
\label{tab:qwen4_public}
\footnotesize
\setlength{\tabcolsep}{3.0pt}
\begin{tabular}{@{}lrrr|rrrr@{}}
\toprule
 & \multicolumn{3}{c|}{\textbf{CanItEdit ($n{=}105$)}} & \multicolumn{4}{c}{\textbf{SWE-Lite Fast-Apply (16K cap)}} \\
\cmidrule(lr){2-4}\cmidrule(lr){5-8}
\textbf{Method (Qwen4)} & \textbf{E2E $\mu{\pm}\sigma$} & \textbf{Pass} & \textbf{Bit-ID} & \textbf{E2E $\mu{\pm}\sigma$} & \textbf{Med.} & \textbf{Ratio} & \textbf{Bit-ID} \\
\midrule
\multicolumn{8}{@{}l}{\textit{Greedy ($T{=}0$, SWE-Lite $n{=}300$; ratio vs.\ Stock $K{=}1$)}} \\
Stock $K{=}1$ & $301.8{\pm}16.6$ & 65/105 & 105/105 & $308.2{\pm}1.6$ & 308 & $1.0\times$ & 300/300 \\
Suffix-only (\tcgdn{}) & $774.5{\pm}633.9$ & 70/105 & 46/105 & $13{,}369{\pm}5{,}419$ & 15,404 & $43.4\times$ & 223/300 \\
Stock \dflash{} & $1{,}137.8{\pm}210.7$ & 67/105 & 31/105 & $1{,}001{\pm}177$ & 945 & $3.2\times$ & 226/300 \\
Unckpt.\ replay & --- & --- & --- & $13{,}714{\pm}4{,}325$ & 15,161 & $44.5\times$ & 221/300 \\
\textbf{\turbo{}} & \textbf{1,675.5${\pm}$995.7} & 66/105 & 41/105 & \textbf{15,039${\pm}$4,492} & \textbf{16,532} & \textbf{48.8$\times$} & 221/300 \\
\midrule
\multicolumn{8}{@{}l}{\textit{Non-greedy exact rejection sampling ($p{=}0.95$, SWE-Lite $n{=}50$; ratio vs.\ \dflash{} $940.6$)}} \\
Stock $K{=}1$ ($T{=}0.6$) & $300.3$ & 70/105 & --- & --- & --- & --- & --- \\
Stock \dflash{} ($T{=}0.6$) & --- & 67/105 & --- & $940.6$ & --- & $1.0\times$ & --- \\
\textbf{\turbo{} ($T{=}0.6$)} & \textbf{1,512.4${\pm}$1,053.8} & 61/105 & --- & \textbf{12,808${\pm}$5,063} & \textbf{14,628} & \textbf{13.6$\times$} & --- \\
\textbf{\turbo{} ($T{=}0.8$)} & --- & --- & --- & \textbf{13,916${\pm}$4,780} & \textbf{15,859} & \textbf{14.8$\times$} & --- \\
\bottomrule
\end{tabular}
\end{table}

\paragraph{Qwen4 Public Benchmarks and Paired Statistics.}
Table~\ref{tab:qwen4_public} evaluates Qwen4-35B-A3B on full public CanItEdit ($n{=}105$) and full SWE-bench Lite Fast-Apply ($n{=}300$, $16{,}384$-token cap).
Across all $300$ SWE-bench Lite files ($293/300$ finishing below the $16\text{K}$ cap under Stock $K{=}1$), \turbo{} averages $15{,}039.4 \pm 4{,}492.0$\,tok/s E2E (median $16{,}532.0$, decode $27{,}969.4$\,tok/s; $48.80\times$ vs.\ $K{=}1$, $300/300$ wins; $15.03\times$ vs.\ \dflash{}, $297/300$ wins).
Separating components on the same $n{=}300$ split: \tcgdn{} and fused kernels carry Suffix-only to $13{,}368.7$\,tok/s ($43.38\times$), while \qfork{} adds $+12.5\%$ ($+1{,}670.7$\,tok/s, 95\% paired CI $[+1{,}204.5, +2{,}137.0]$, $247/300$ wins), and chunk-checkpoint commit adds $+9.7\%$ over our uncheckpointed replay reimplementation ($+1{,}325.3$\,tok/s, $[+986.8, +1{,}663.8]$, $268/300$ wins).
Qwen4 SWE-Lite measures throughput, bit-identity, and AST equivalence rather than repository unit-test execution: \turbo{} matches the other speculative engines on bit-identity ($221/300$ vs.\ $221$--$226/300$) and valid Python ($205/300$ vs.\ $204/300$ for $K{=}1$, reflecting the $32\text{K}$-char input cap in \S\ref{sec:setup}), with $186/200$ ($93.0\%$) AST-identical to $K{=}1$ among the $200$ pairs parsing in both engines (unit tests were not run on the $14$ differing ASTs).
On CanItEdit ($n{=}105$), \turbo{} averages $1{,}675.5$\,tok/s E2E ($+901.0$\,tok/s vs.\ Suffix-only, $[+767.7, +1{,}034.4]$, $104/105$; $+537.8$\,tok/s vs.\ \dflash{}, $75/105$), with non-significant tie-break pass spread ($70/105$ Suffix-only, $p{=}0.12$; $66/105$ \turbo{}, $p{=}1.00$; $65/105$ $K{=}1$).
Because \cgdn{}/\tcgdn{} commit depends only on the accepted length $\tau_K$, wide verification extends directly to exact non-greedy rejection sampling~\citep{leviathan2023fast}.
Naive $[K, V]$ sorting over Qwen4's $248{,}320$-token vocabulary takes $16.42$\,ms at $K{=}768$ ($33.01$\,ms at $K{=}1{,}664$); replacing it with a zero-sort streaming Triton kernel that computes per-row $(p_{\text{cand}}, s_{>}, p_{\max}, n_{>})$ in one BF16 pass and filters only the single rejected bonus row cuts sampling to $0.90$\,ms at $K{=}768$ ($18.2\times$) and $1.15$\,ms at $K{=}1{,}664$ ($28.7\times$, $125/125$ exact match vs.\ $[K, V]$ sort across $T, p, k, \text{min-}p$).
End-to-end on the $n{=}50$ SWE-Lite subset ($p{=}0.95$), \turbo{} sustains $12{,}807.8 \pm 5{,}062.9$\,tok/s E2E ($23{,}944.6$ decode, $13.62\times$ vs.\ \dflash{} $940.6$) at $T{=}0.6$ and $13{,}915.9 \pm 4{,}780.0$\,tok/s E2E ($25{,}519.3$ decode, $14.80\times$) at $T{=}0.8$, and $1{,}512.4 \pm 1{,}053.8$\,tok/s E2E ($5.04\times$ vs.\ $K{=}1$ $300.3$) on CanItEdit ($n{=}105$, $T{=}0.6$; $61/105$ pass, vs.\ $66/105$ prior seed, $70/105$ $K{=}1$ $p{=}0.34$, $67/105$ \dflash{} $p{=}1.00$).
Internal Qwen4 12-task ($3{,}304.7$\,tok/s E2E, $10.76\times$, $11/12$ pass), 5-task ($13{,}097.6$\,tok/s decode, $30{,}900.4$\,tok/s best-of-5 peak), 5-turn agentic ($7.80$\,s vs.\ $86.70$\,s), and concurrency results appear in Appendix~\ref{app:tables}.

\begin{figure}[t]
\centering
\begin{tikzpicture}
\begin{axis}[
  name=axsc,
  width=0.41\textwidth,
  height=3.6cm,
  xlabel={Verification Width $K$ (tokens)},
  ylabel={30L Commit Latency (ms)},
  xtick={16,384,768,1024,1664},
  xticklabels={16,384,768,1024,1664},
  ymin=0, ymax=7.0,
  xlabel style={font=\footnotesize},
  ylabel style={font=\footnotesize},
  tick label style={font=\scriptsize},
  legend style={font=\scriptsize, at={(0.03,0.97)}, anchor=north west, draw=black!25, fill=white},
  grid=major,
  grid style={dashed, gray!30}
]
  \addplot[color=corange!90!black, mark=triangle*, thick, dashed] coordinates {(16,0.077) (32,0.132) (64,0.240) (128,0.517) (256,1.019) (384,1.512) (768,3.001) (1024,3.990) (1664,6.466)};
  \addplot[color=cblue!85!black, mark=square*, thick] coordinates {(16,0.028) (32,0.046) (64,0.095) (128,0.184) (256,0.354) (384,0.523) (768,1.032) (1024,1.372) (1664,2.220)};
  \addplot[color=cteal!90!black, mark=*, thick] coordinates {(16,0.057) (32,0.110) (64,0.219) (128,0.221) (256,0.221) (384,0.221) (768,0.222) (1024,0.221) (1664,0.221)};
  \legend{Unckpt.\ ReplaySSM, \cgdn{} ($O(Kd)$), \tcgdn{} ($B{=}64$)}
\end{axis}
\begin{axis}[
  at={(axsc.south east)},
  xshift=2.5cm,
  width=0.41\textwidth,
  height=3.6cm,
  xlabel={Edit Hunks in 2,950-Token Module},
  ylabel={E2E (ktok/s)},
  xtick={1,3,6,12,20},
  ytick={0,2,4,6,8,10,12},
  scaled y ticks=false,
  ymin=0, ymax=13.0,
  xlabel style={font=\footnotesize},
  ylabel style={font=\footnotesize},
  tick label style={font=\scriptsize},
  legend style={font=\scriptsize, at={(0.5,1.06)}, anchor=south, legend columns=2, draw=black!25, fill=white},
  grid=major,
  grid style={dashed, gray!30}
]
  \addplot[color=cpurple!85!black, mark=diamond*, thick, dashdotted] coordinates {(1,11.628) (3,6.512) (6,4.594) (12,2.746) (20,1.831)};
  \addplot[color=cteal!90!black, mark=*, thick] coordinates {(1,10.701) (3,6.764) (6,4.535) (12,2.450) (20,1.689)};
  \addplot[color=corange!90!black, mark=triangle*, thick, dashed] coordinates {(1,7.855) (3,4.452) (6,2.686) (12,1.449) (20,0.913)};
  \addplot[color=cblue!85!black, mark=square*, thick, dotted] coordinates {(1,1.487) (3,1.503) (6,1.505) (12,1.492) (20,1.503)};
  \legend{Inter-step (\tcgdn{}), \qfork{} (\tcgdn{}), Suffix-only (\tcgdn{}), Stock \dflash{}}
\end{axis}
\end{tikzpicture}
\caption{\textbf{Left:} Worst-case ($\tau_K{=}K{-}1$) 30-layer GDN commit scaling on B200: \cgdn{} leads for $K{\le}128$ (SGLang's ReplaySSM \emph{verify} kernel overflows SMEM above $K{=}32$, while Table~\ref{tab:replay_commit} benchmarks its standalone \emph{commit} kernel up to $c{=}384$); \tcgdn{} crosses below \cgdn{} at $K{=}256$ (matching Proposition~\ref{prop:wy_ckpt}(c)'s $K^*{=}166.2$) and stays flat at $0.221$\,ms up to $K{=}1{,}664$ ($29.3\times$ vs.\ uncheckpointed ReplaySSM). \textbf{Right:} Edit-density sweep on Qwen4-35B-A3B ($1 \to 20$ mid-file hunks, 3 runs/point, in ktok/s): Suffix-only drops below \dflash{} at $12{+}$ hunks ($1.45 \to 0.91$\,ktok/s), while both Inter-step switching and \qfork{} on \tcgdn{} stay above both baselines ($1.83$ and $1.69$ vs.\ $1.50$\,ktok/s at $20$ hunks).}
\label{fig:scaling_density}
\end{figure}
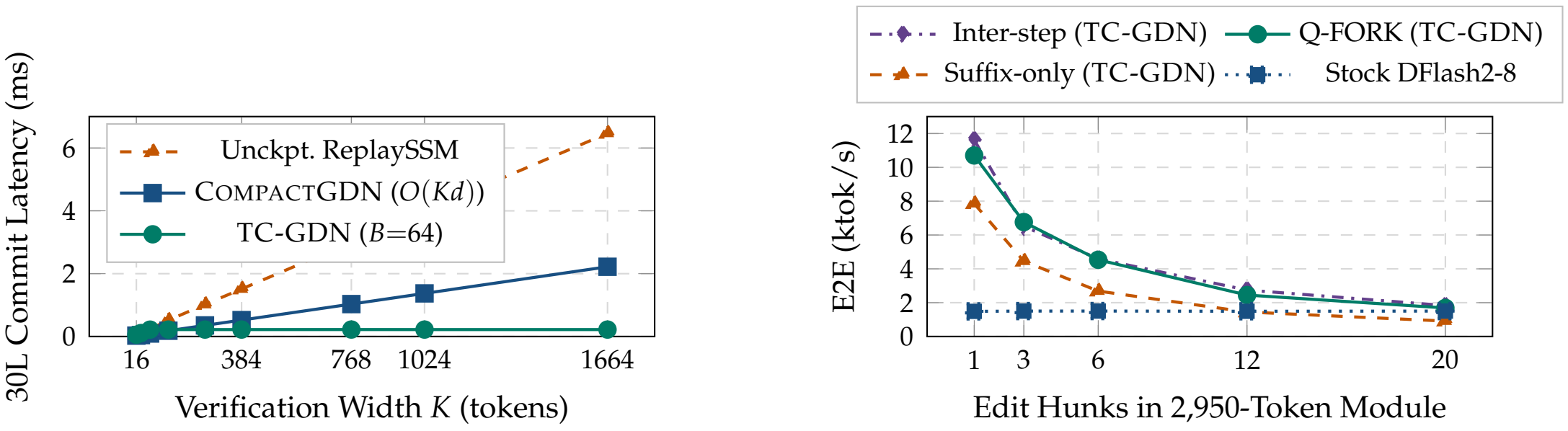

\paragraph{Cross-Architecture Generality (DeltaNet-1.3B, RWKV-7 DPLR) and Scaling Curves.}
Running the unmodified \cgdn{} and \tcgdn{} CUDA kernels on open non-Qwen \textbf{\texttt{fla-hub/delta\_net-1.3B-100B}}~\citep{yang2024parallelizing} ($L{=}24, H{=}16, d{=}128, r{=}1, g_t{=}1$, no MoE, no attention) cuts rollback memory $31.9\times$ ($20.94\,\text{GB} \to 656.9\,\text{MB}$ at $K{=}1{,}664$, commit $0.013$--$1.096$\,ms), while \tcgdn{}'s chunk-checkpoint buffer requires $327.2$\,MB ($64.0\times$ below naive states; tail replay reuses forward activations) and keeps commit latency flat at $0.104$\,ms from $K{=}64$ to $K{=}1{,}664$ ($32.8\times$ vs.\ our uncheckpointed input-replay baseline's $3.415$\,ms); an independent 24-layer weight-timing pass measures $3.406$\,ms at $K{=}1$ vs.\ $4.248$\,ms at $K{=}256$--$768$ (analytical $54$K--$163$K\,tok/s ceiling at $90\%$ acceptance).
At rank $r{=}2$, a kernel-level B200 \texttt{torch.compile} benchmark using \textbf{RWKV-7-1.5B} layer dimensions~\citep{peng2025rwkv7} ($L{=}24, H{=}32, d{=}64$, random FP32 states/inputs, not a trained checkpoint) cuts worst-case commit vs.\ our uncheckpointed input-replay kernel by $15.33\times$ at $K{=}64$ ($1.452 \to 0.095$\,ms), $8.46\times$ at $K{=}256$ ($5.942 \to 0.702$\,ms), and $8.14\times$ at $K{=}384$ ($8.946 \to 1.100$\,ms) with $6.40\times$ memory compression ($2{,}415.9 \to 377.5$\,MB) and FP32 exactness ($\max|\Delta\mathbf{S}|_\infty = 7.45{\times}10^{-9}$).
In the same \texttt{torch.compile} scaffold (isolating representation gain rather than hand-tuned CUDA latency), committing the accepted root-to-leaf path across 30 Qwen4 GDN layers on arbitrary speculative trees ($K \in \{85, 127, 156, 255\}$, branching $2$--$5$, depth $4$--$8$) yields a consistent $1.62$--$1.63\times$ speedup over input-tuple replay, scaling strictly with \emph{path depth} ($0.653$/$0.655$\,ms at depth $4$ for $K{=}85$/$156$; $1.133$\,ms at depth $7$; $1.290$\,ms at depth $8$), $31.88\times$ memory compression, and $0.0$ max FP32 diff.
Figure~\ref{fig:scaling_density} plots the Qwen4 $K{=}16..1{,}664$ commit crossover (left) and the 4-curve edit-density sweep (right): on Qwen4's narrower $K_d{=}8$ drafter, inter-step switching on our \tcgdn{} engine beats \qfork{} by ${\approx}8\%$ across densities ($11.63 \to 1.83$ vs.\ $10.70 \to 1.69$\,ktok/s, $1.48$--$2.00\times$ over Suffix-only), whereas on Qwen3.6's wider $K_d{=}16$ \kref{} drafter (Table~\ref{tab:qfork_policy}), \qfork{} leads inter-step switching by $1.10$--$1.12\times$---showing that the rollback engine is the primary enabler while optimal drafting policy depends on drafter width $K_d$.

\subsection{Fidelity, Failure Modes, and Observed Regressions}
\label{sec:regressions}

\begin{enumerate}[leftmargin=1.3em,itemsep=1.5pt,topsep=2pt]
  \item \textbf{Floating-point tie-breaks.} Non-associative reductions across $K \in \{1..1{,}664\}$ flip rare near-tie tokens: Qwen4 12-task bit-identity vs.\ $K{=}1$ is $3/12$--$5/12$ across all speculative engines ($11/12$ pass@1 on all); Qwen3.6 SWE bugfix ($n{=}122$) spans $19$--$23/122$ ($79/122$, $0$ discordant on Fast-Apply); Qwen3.6 CanItEdit is $71/105$ shipped default vs.\ $63/105$ in the \texttt{--fp32-gdn-state} ablation. Wide verification is thus \emph{functionally equivalent up to FP tie-breaks}, not bit-exact.
  \item \textbf{\texttt{sql\_migrator} regression ($6{,}077 \to 2{,}034$\,tok/s).} Raising $K_{\max}$ from $768$ to $1{,}664$ increases decode time from $57.1$\,ms ($719$ tok) to $307.8$\,ms ($718$ tok), both passing unit tests; step-level traces were not logged.
  \item \textbf{Short-span edit overshoot.} On Qwen4's three dense edit tasks (Appendix Table~\ref{tab:qwen4_tasks}), $K_{\max}{=}384$ beats $K_{\max}{=}1{,}664$ (\texttt{edit\_lru\_ttl} $1{,}946$ vs.\ $1{,}205$; \texttt{edit\_json\_rpc} $3{,}368$ vs.\ $2{,}116$; \texttt{edit\_orderbook} $3{,}648$ vs.\ $3{,}205$\,tok/s).
  \item \textbf{$32\text{K}$-context dip.} On Qwen3.6 (Appendix Table~\ref{tab:scaling_conc}), \turbo{} trails \kref{} at $32\text{K}$ context ($2{,}534$ vs.\ $3{,}097$\,tok/s) before leading again at $64\text{K}$--$128\text{K}$.
\end{enumerate}

\section{Conclusion and Limitations}
\label{sec:conclusion}

We established two rollback mechanisms for matrix-state recurrences---zero-overhead post-projection rank-$r$ tuple caching (\cgdn{}, Lemma~\ref{lem:rank1}, for state-dependent recurrences including delta-rule layers and RWKV-7 DPLR) and chunk-checkpointed Tensor-Core WY verification (\tcgdn{}, Proposition~\ref{prop:wy_ckpt}, generalizing across matrix-state mixers)---making wide speculative verification ($K > 1{,}000$) feasible for the first time on hybrid recurrent decoders, complemented by supporting kernel fusion and secondary \qfork{} drafting.

\paragraph{Limitations.}
(1)~Large speedups require $\ge 40\%$ output reuse (Figure~\ref{fig:reuse_xray}); on cold generation, \turbo{} matches the neural drafter, and at $c{=}32$ continuous batching wins on cold aggregate ($1{,}404$ vs.\ $713$\,tok/s).
(2)~End-to-end wide verification currently targets single-stream serving ($bs{=}1$), and our zero-sort non-greedy exact rejection sampler ($T \in \{0.6, 0.8\}$, $p{=}0.95$) is integrated in the Qwen4 engine (not yet ported to Qwen3.6's custom worker); $bs{>}1$ wide verification, online acceptance-adaptive width controllers, and end-to-end serving on non-Qwen recurrent models (beyond our DeltaNet-1.3B and RWKV-7 kernel validations) remain future work.

\bibliographystyle{plainnat}
\bibliography{refs}

\section*{Impact Statement}
This paper presents speculative decoding rollback algorithms and GPU kernels for hybrid linear-attention and MoE language models.
Amortizing weight reads over wide verification lowers single-GPU latency and energy per software-engineering edit without modifying target weights.
Cross-turn suffix rings must remain scoped to authenticated sessions and are disabled by default.

\clearpage
\appendix

\section{Mathematical Proofs and Multi-Subsystem Rollback Invariants}
\label{app:proofs}

\paragraph{Proof of Proposition~\ref{prop:wy_ckpt}.}
(a)~Storing $K$ intermediate $d_v \times d_k$ matrices of $b_s$ bytes across $L$ GDN layers and $H_v$ heads consumes $K L H_v d_v d_k b_s$ bytes ($12.08$\,GB $= 11.25$\,GiB at $K{=}384, L{=}30, H_v{=}32, d{=}128, b_s{=}2$). Caching $(g_{t,h}, \mathbf{k}_{t,g}, \mathbf{u}_{t,h})$ stores $d_k + d_v + 1 = 257$ elements of $b_t$ bytes ($1{,}028$\,B vs.\ $32{,}768$\,B for $b_t{=}4, b_s{=}2$), reducing memory by $\frac{b_s d_k d_v}{b_t (d_k + d_v + 1)} = 31.88\times$.
(b)~Materializing $K$ BF16 states across $S{=}5$ pool slots at $K_{\max}{=}1{,}664$ requires $243.75$\,GiB ($> 183.4$\,GiB HBM). Storing only chunk-end checkpoints $\{\mathbf{H}_{mB}\}_{m=1}^{K/B}$ ($B{=}64$) uses $817.9$\,MB ($320\times$ reduction vs.\ naive 5-slot history), raises recurrence arithmetic intensity from $O(1)$ to $\Theta(B)$, and bounds tail replay to $r = \tau_K \bmod B \le B{-}1$ steps.
(c)~Because \texttt{commit\_wy\_tail} reuses the forward-pass activations already held for verification, \tcgdn{}'s dedicated rollback buffer is $M_{\text{ck}}(K,B) = \frac{K}{B}d^2 b_s$, trading $O(1/B)$ checkpoint memory against worst-case commit latency $T_{\text{ck}}(B) = t_{\text{load}} + (B{-}1)t_{\text{step}}$. Equating $T_{\text{ck}}(B)$ to uncheckpointed $T_{\text{lin}}(K) = K t_{\text{step}}$ yields $K^* = (B{-}1) + t_{\text{load}}/t_{\text{step}}$ ($166.2$ at $B{=}64$, $t_{\text{step}}{=}1.33\,\mu\text{s/tok}$, $t_{\text{load}}{=}0.137$\,ms). \hfill$\square$

\paragraph{Proof of Lemma~\ref{lem:rank1} and Proposition~\ref{prop:bf16}.}
Absorbing $\mathbf{H}_{t-1,h}\mathbf{k}_{t,g}$ into $\mathbf{u}_{t,h}$ makes $\mathbf{H}_{t,h} = g_{t,h}\mathbf{H}_{t-1,h} + \mathbf{u}_{t,h}\mathbf{k}_{t,g}^\top$ element-wise independent across $(r,j)$ with zero cross-lane reductions.
On $\{\tau_{K_1} < K_1\}$, prefix agreement forces $\tau_{K_2} = \tau_{K_1}$, yielding $\mathbb{E}[\tau_{K_2}-\tau_{K_1}] \le P(\tau_{K_1}{=}K_1)(K_2-K_1)$.
Subtracting Eq.~\eqref{eq:gdn} yields $\tilde{\mathbf{H}}_t - \mathbf{H}_t = g_t(\tilde{\mathbf{H}}_{t-1}-\mathbf{H}_{t-1})(\mathbf{I}-\beta_t\mathbf{k}_t\mathbf{k}_t^\top) + \boldsymbol{\xi}_t$; since $\|\mathbf{k}_t\|_2{=}1$ and $\beta_t \in (0,1)$, $\|\mathbf{I}-\beta_t\mathbf{k}_t\mathbf{k}_t^\top\|_2 = 1$, giving Proposition~\ref{prop:bf16} by induction. \hfill$\square$

\paragraph{4-Subsystem Qwen4 Rollback.}
On commit of $\tau_K \in [1, K]$, we synchronously scatter slice $\tau_K{-}1$ across: (1)~\tcgdn{} + causal \texttt{conv1d} window, (2)~Layer-2 PLE \texttt{ShortConvPool} ($K_{\max}{\times}8192{\times}9$), (3)~Layer-2 PLE \texttt{NGramPool} ($K_{\max}{\times}2$), and (4)~QSA's $2{,}048$-row pending ring.

\section{Additional Qwen4 and Qwen3.6 Benchmarks and Kernel Audit}
\label{app:tables}

\begin{table}[h]
\centering
\caption{Internal Qwen4-35B-A3B coding suites on B200 ($T{=}0$): (left) 12-task logged configuration progression ($11/12$ pass@1 on all 7 runs); (right) 5-task long-span suite ($5$ runs/task, $50/50$ pass). On a 5-turn autonomous agentic build (Node.js tests), \turbo{} finishes in $7.80$\,s ($3{,}468$\,tok/s E2E, $5/5$ pass) vs.\ $86.70$\,s ($K{=}1$) and $23.38$\,s (\dflash{}); on \texttt{py\_sdk\_2k} ($n{=}16$ concurrent), $c{=}1$ \turbo{} sustains $11{,}211$\,tok/s ($0.18$\,s med.) vs.\ $bs{=}16$ \dflash{} $9{,}538$\,tok/s ($3.38$\,s med.).}
\label{tab:qwen4_internal}
\footnotesize
\setlength{\tabcolsep}{4pt}
\begin{tabular}{@{}lrrr|lrrr@{}}
\toprule
\textbf{12-Task Config} & \textbf{E2E} & \textbf{vs.\ $K{=}1$} & \textbf{Bit-ID} & \textbf{5-Task Suite ($K_{\max}{=}1664$)} & \textbf{\dflash{}} & \textbf{Mean Dec} & \textbf{Peak Dec} \\
\midrule
Stock $K{=}1$ & 307.3 & $1.00\times$ & 12/12 & \texttt{swe\_patch\_raft\_kv} ($3{,}249$ tok) & 1,224.9 & \textbf{25,853.4} & \textbf{30,900.4} \\
Stock \mtp{} & 621.0 & $2.02\times$ & 5/12 & \texttt{fastapply\_raft\_cas} ($3{,}230$ tok) & 1,452.9 & 14,842.0 & 15,133.0 \\
Stock \dflash{} & 1,323.3 & $4.31\times$ & 4/12 & \texttt{py\_sdk\_2k} ($2{,}029$ tok) & 1,550.9 & 14,740.1 & 14,942.9 \\
\turbo{} $K{=}256$ & 2,260.6 & $7.36\times$ & 5/12 & \texttt{enterprise\_py\_pool} ($1{,}543$ tok) & 1,561.7 & 6,980.9 & 7,005.7 \\
\turbo{} $K{=}384$ & 2,498.2 & $8.13\times$ & 5/12 & \texttt{enterprise\_k8s\_fleet} ($1{,}522$ tok) & 1,561.5 & 3,071.8 & 3,078.9 \\
\turbo{} $K{=}768$ & 3,073.3 & $10.00\times$ & 3/12 & \textbf{5-Task Mean ($50/50$ pass)} & 1,414.3 & \textbf{13,097.6} & \textbf{14,212.2} \\
\turbo{} $K{=}1664$ & \textbf{3,304.7} & \textbf{10.76$\times$} & 5/12 & \multicolumn{4}{l}{\scriptsize 12-task $K{=}1664$ Dec mean $5{,}156.0$; 5-task E2E mean $9{,}753.3$.} \\
\bottomrule
\end{tabular}
\end{table}

\begin{table}[h]
\centering
\caption{Per-task breakdown across all 12 executable tasks on \textbf{Qwen4-35B-A3B} (B200, greedy $T{=}0$, $11/12$ pass@1 on all engines). \texttt{Out Tok} shows $K_{\max}{=}1{,}664$ tokens (\texttt{sql\_migrator} produced $719$ at $K{=}768$ and $718$ at $K{=}1{,}664$).}
\label{tab:qwen4_tasks}
\footnotesize
\setlength{\tabcolsep}{4pt}
\begin{tabular}{@{}lrrrrrrrr@{}}
\toprule
\textbf{Task ID} & \textbf{Tok} & \textbf{$K{=}1$} & \textbf{\mtp{}} & \textbf{\dflash{}} & \textbf{$K{=}384$} & \textbf{$K{=}768$} & \textbf{$K{=}1664$ E2E} & \textbf{$K{=}1664$ Dec} \\
\midrule
\texttt{swe\_patch\_invoice} & 1,072 & 306.8 & 656.8 & 1,487.8 & 4,981.9 & 7,414.8 & \textbf{9,799.4} & \textbf{16,860.8} \\
\texttt{swe\_patch\_ratelimiter} & 680 & 306.2 & 649.6 & 1,450.7 & 3,670.3 & 5,704.6 & \textbf{7,154.7} & \textbf{13,825.1} \\
\texttt{swe\_patch\_dag\_scheduler} & 818 & 306.3 & 628.4 & 1,463.8 & 3,441.1 & 6,386.6 & \textbf{8,044.4} & \textbf{14,807.0} \\
\texttt{swe\_fastapply\_sql\_migrator} & 718 & 305.9 & 615.7 & 1,338.0 & 2,899.3 & \textbf{6,077.3} & 2,034.0 & 2,329.4 \\
\texttt{edit\_lru\_ttl} & 1,168 & 307.7 & 642.5 & 1,349.9 & \textbf{1,945.6} & 1,098.0 & 1,205.1 & 1,264.9 \\
\texttt{edit\_json\_rpc\_router} & 754 & 306.6 & 641.3 & 1,400.4 & \textbf{3,368.3} & 1,917.7 & 2,116.1 & 2,422.2 \\
\texttt{edit\_orderbook\_matching} & 893 & 307.2 & 646.0 & 1,432.1 & \textbf{3,647.6} & 2,652.4 & 3,205.4 & 3,890.0 \\
\texttt{agentic\_turn1\_kvstore} & 950 & 307.2 & 600.0 & \textbf{1,034.6} & 1,028.5 & 1,017.7 & 1,026.2 & 1,079.2 \\
\texttt{agentic\_turn2\_mvcc\_snapshot} & 1,542 & 307.1 & 634.9 & 1,379.1 & 1,543.6 & 1,100.9 & \textbf{1,549.7} & \textbf{1,627.2} \\
\texttt{cold\_tarjan\_scc} & 920 & 310.2 & 587.8 & \textbf{1,234.2} & 1,201.6 & 1,223.3 & 1,225.6 & 1,309.5 \\
\texttt{cold\_astar\_grid} & 652 & 306.2 & 561.9 & \textbf{1,189.7} & 1,146.6 & 1,161.5 & 1,178.7 & 1,289.4 \\
\texttt{cold\_expr\_parser} & 1,259 & 309.9 & 587.1 & 1,119.8 & 1,103.7 & \textbf{1,124.6} & 1,117.5 & 1,167.5 \\
\midrule
\textbf{12-Task Mean ($11/12$ Pass)} & --- & \textbf{307.3} & \textbf{621.0} & \textbf{1,323.3} & \textbf{2,498.2} & \textbf{3,073.3} & \textbf{3,304.7} & \textbf{5,156.0} \\
\bottomrule
\end{tabular}
\end{table}

\begin{table}[h]
\centering
\caption{Qwen3.6-35B-A3B scaling on B200: (left) output-reuse sweep ($2{,}951$-tok module), (center) $4\text{K} \to 128\text{K}$ context scaling, and (right) concurrency ($c \in \{1..32\}$). On the $n{=}122$ runnable SWE-bench Lite subset, all 5 engines pass the same $79/122$ Fast-Apply tests ($0$ discordant); bugfix passes are $20$ (\base{}), $23$ (\kref{}), $21$ (\kref{}+FP32), $19$ (\turbo{}), and $20$ (\turbo{}+FP32).}
\label{tab:scaling_conc}
\footnotesize
\setlength{\tabcolsep}{3.5pt}
\begin{tabular}{@{}rrr|lrrr|lrrr@{}}
\toprule
\textbf{Reuse} & \textbf{\kref{}} & \textbf{\turbo{}} & \textbf{Ctx} & \textbf{\base{}} & \textbf{\kref{}} & \textbf{\turbo{}} & \textbf{Load, $c$} & \textbf{\base{}} & \textbf{\kref{}} & \textbf{\turbo{}} \\
\midrule
0\% & 1,684 & 1,684 & 4K & 341.5 & 3,250 & \textbf{6,820} & SWE, $c{=}1$ & 331 & 2,940 & \textbf{6,476} \\
40\% & 1,891 & 2,494 & 8K & 338.2 & 3,305 & \textbf{7,940} & SWE, $c{=}8$ & 1,673 & 2,945 & \textbf{6,480} \\
70\% & 2,912 & 4,794 & 32K & 323.1 & \textbf{3,097} & 2,534 & SWE, $c{=}32$ & 3,644 & 2,943 & \textbf{6,498} \\
90\% & 3,347 & 7,113 & 64K & 312.8 & 2,736 & \textbf{2,781} & HE, $c{=}1$ & 249 & \textbf{712} & 700 \\
100\% & 3,640 & \textbf{16,512} & 128K & 295.4 & 2,863 & \textbf{3,527} & HE, $c{=}32$ & \textbf{1,404} & 716 & 713 \\
\bottomrule
\end{tabular}
\end{table}

\begin{table}[h]
\centering
\caption{Compiled Blackwell (\texttt{sm\_100a}) kernel audit across Qwen4-35B-A3B (top) and Qwen3.6-35B-A3B (bottom); $0$\,B stack frame and $0$\,B register spills.}
\label{tab:kernel_audit}
\footnotesize
\setlength{\tabcolsep}{4pt}
\begin{tabular}{@{}llrl@{}}
\toprule
\textbf{Model \& Kernel} & \textbf{Config} & \textbf{SMEM} & \textbf{Measured B200 Latency \& Parity} \\
\midrule
Q4: \texttt{prepare\_wy\_gdn} + TC WY & $B{=}64$ & $0$\,B & $2.230$\,ms/30L @ $K{=}768$ ($4.85\times$ vs.\ $10.83$\,ms; $6.1\text{e-}5$ diff) \\
Q4: \texttt{commit\_wy\_tail\_kernel} & $(64,30)$ & $49.7$\,KB & $\le 0.223$\,ms/30L @ $\tau_K{=}767$ ($9.8\text{e-}4$ diff; $817.9$\,MB ckpts) \\
Q4: \texttt{fast\_conv1d\_verify\_c\_contig} & 128 thr & $2.3$\,KB & $0.637$\,ms/30L @ $K{=}768$ ($21.9\times$ vs.\ $13.98$\,ms; $0.0$ diff) \\
Q4: \texttt{build\_qsa\_union16} + \texttt{m128} & \texttt{nw=8} & $65.6$\,KB & $1.129$\,ms/10L @ $K{=}768$ ($9.32\times$ vs.\ $10.52$\,ms; $4.9\text{e-}4$ diff) \\
Q4: \texttt{hc\_combine\_norm\_and\_gate} & 256 thr & $160$\,B & $0.865$\,ms/80 stg @ $K{=}768$ ($1.70\times$ vs.\ $1.472$\,ms) \\
Q4: \texttt{fast\_softcap\_argmax\_bf16} & 256 thr & $64$\,B & $0.149$\,ms @ $K{=}768$ ($2.45\times$ vs.\ $0.366$\,ms; $0$ diff) \\
Q4: \texttt{\_cand\_reject\_stats} (Triton) & $B_V{=}4096$ & $0$\,B & $0.90$\,ms @ $K{=}768$ ($18.2\times$); $1.15$\,ms @ $K{=}1664$ ($28.7\times$; exact) \\
\midrule
Q3.6: \texttt{moe\_postnorm\_dualquant} & 40 regs & $4.1$\,KB & $1.94\,\mu$s/L ($0$ diff; residual + norm + NVFP4/FP8) \\
Q3.6: \texttt{umma8\_m32\_qkv} + \texttt{fp8lin} & 72 regs & $32$\,KB & $7.64$--$8.45\,\mu$s/L QKV; $6.84\,\mu$s/L out ($0$ diff) \\
Q3.6: \texttt{dflash\_c5\_conv\_norm} & 54 regs & $64.0$\,KB & $0.60$\,ms full 6-layer \kref{} draft pass ($0$ diff) \\
Q3.6: \texttt{gdn\_chain\_mtp} + \texttt{commit} & 74 regs & $36.6$\,KB & $4.08$\,ms fwd + $99.2\,\mu$s 2-ckpt commit/30L @ $K{=}384$ \\
Q3.6: \texttt{gdn\_tree\_mtp\_m32} & 63 regs & $128$\,KB & $27.8\,\mu$s/L GDN (8-fork SMEM; $-29.4\%$ cold steps) \\
\bottomrule
\end{tabular}
\end{table}

\paragraph{3-Turn SWE Coding Agent.}
On a leak-free 3-turn Qwen3.6 SWE coding agent ($n{=}40$), \turbo{} cuts wall time $4.50\times$ ($12.09 \to 2.69$\,s, matching $6/40$ resolved; \kref{} $3.12$\,s, $5/40$).

\section{Cross-Vendor Portability: AMD Instinct MI325X (\texttt{gfx942})}
\label{app:amd_mi325x}

We ported all $17$ C++/CUDA exports in \texttt{compact\_gdn\_m32\_mk.cu} to native HIP (\texttt{gfx942}, CDNA3) on one \textbf{AMD Instinct MI325X} ($256$\,GiB HBM3E @ $6.0$\,TB/s, PyTorch $2.12.0{+}$ROCm $7.14.0$, Triton $3.7.1$), using wave64-safe $32$-lane shuffles, $32.8$\,KB LDS union bitmasks, Triton FLA MFMA \tcgdn{} ($8.29\times$ at $K{=}768$, $35.01 \to 4.22$\,ms; $10.83\times$ at $K{=}1{,}664$, $75.80 \to 7.00$\,ms), and a custom-tuned MI325X $E{=}256, N{=}512$ FP8 Triton MoE config ($1.40$--$3.68\times$ MoE speedup; Table~\ref{tab:mi325x}).

\begin{table}[h]
\centering
\caption{Cross-vendor AMD Instinct MI325X (\texttt{gfx942}, FP8) serving benchmarks on the 5-task long-span suite ($T{=}0$, zero session ring).}
\label{tab:mi325x}
\footnotesize
\setlength{\tabcolsep}{3.5pt}
\begin{tabular}{@{}llrrrr@{}}
\toprule
\textbf{Model (FP8)} & \textbf{Engine / Mode} & \textbf{Pure} & \textbf{Stream} & \textbf{E2E} & \textbf{vs.\ $K{=}1$} \\
\midrule
Qwen3.6-35B & Stock $K{=}1$ (tuned FP8) & 117.7 & 117.9 & 117.3 & $1.0\times$ \\
Qwen3.6-35B & \dash{} ($K{=}16$, 5/5 PASS) & 949.6 & 950.4 & 917.1 & $8.1\times$ \\
Qwen3.6-35B & \turbo{} (HIP \cgdn{}) & 9,027.2 & 11,549.4 & 7,126.7 & $76.7\times$ \\
Qwen3.6-35B & \textbf{\turbo{} (MFMA \tcgdn{})} & \textbf{14,522.0} & \textbf{18,512.0} & \textbf{10,133.2} & \textbf{123.4$\times$} \\
\midrule
Qwen4-35B & Stock $K{=}1$ (tuned FP8) & 81.4 & 81.5 & 81.1 & $1.0\times$ \\
Qwen4-35B & \dflash{} ($K{=}8$, 5/5 PASS) & 459.3 & 462.2 & 451.9 & $5.6\times$ \\
Qwen4-35B & \turbo{} (HIP \cgdn{}, $K{\le}1664$) & 6,286.8 & 6,957.7 & 5,197.0 & $77.2\times$ \\
Qwen4-35B & \textbf{\turbo{} (MFMA \tcgdn{})} & \textbf{8,123.6} & \textbf{8,786.1} & \textbf{6,364.7} & \textbf{99.8$\times$} \\
\bottomrule
\end{tabular}
\end{table}

\end{document}